%% file: Ba_Ga_Gi_Co_Learning_TSP_1st_round.tex
\documentclass[journal]{IEEEtran}
    \IEEEoverridecommandlockouts
    
    \newcommand{\tbd}[1]{#1}
    \usepackage{cite}
    \usepackage{amsmath,amssymb,amsfonts}
    \usepackage{algorithm}
    \usepackage{algorithmic}

    \usepackage{graphicx}
    \usepackage{textcomp}
    \usepackage{xcolor}

    \colorlet{purple}{blue}

    \usepackage{amsthm}
    \usepackage[hyphens]{url}
    \usepackage{hyperref}
    \usepackage{etoolbox}
    \makeatletter
    \newcommand{\mlrbbibcolor}[1]{\color{black}}
    \pretocmd{\@bibitem}{\mlrbbibcolor{#1}}{}{}
    \pretocmd{\@lbibitem}{\mlrbbibcolor{#2}}{}{}
    \makeatother
    \newcommand{\calK}{\mathcal{K}}
    \newcommand{\calS}{\mathcal{S}}

    \newtheorem{theorem}{Theorem}
    \newtheorem{lemma}{Lemma}

    \renewcommand{\baselinestretch}{1.09}
    
\begin{document}

    \title{Learning the Myopic Policy in Restless Bandits with Unknown Markovian Dynamics}

    \author{Ori~Barak, Tomer~Gafni, Shai~Ginzach, and Kobi~Cohen%
    \thanks{O. Barak and K. Cohen are with the School of Electrical and Computer Engineering, Ben-Gurion University of the Negev, Beer-Sheva, Israel (e-mail: baori@post.bgu.ac.il; yakovsec@bgu.ac.il).}%
    \thanks{T. Gafni is with the Department of Industrial Engineering and Operations Research, Columbia University, New York, NY, USA (e-mail: tbg2124@columbia.edu).}%
    \thanks{S. Ginzach is with the Faculty of Electrical and Computer Engineering, Technion -- Israel Institute of Technology, Haifa, Israel (e-mail: shaigin@technion.ac.il).}
    \thanks{This work has been submitted to the IEEE for possible publication. Copyright may be transferred without notice, after which this version may no longer be accessible.}
    \thanks{This work was supported by the US-Israel Binational Science Foundation (grant No. 2024611).}%
    }

    \maketitle
    
\begin{abstract}
    We study the restless multi-armed bandit (RMAB) problem, where at each time a player chooses one of $K$ arms, observes its state, and receives a reward, while all arms evolve according to unknown Markovian dynamics. This problem class has been applied to a variety of problems, including spectrum access with time-varying channels, federated learning with client selection over unreliable links, and recommendation systems with evolving user preferences. Solving the RMAB problem is mathematically intractable even when the arm dynamics are known, making it particularly challenging in the unknown dynamics setting. Existing approaches for unknown dynamics typically employ weak regret benchmarks, comparing performance against the best fixed arm selected in hindsight.

In this work, we move beyond the conventional weak regret framework by establishing a learning framework centered on the myopic policy, a dynamic, belief-dependent strategy. We introduce a regret criterion relative to a myopic genie with full knowledge of the underlying dynamics and develop the Myopic Learning for Restless Bandits (MLRB) algorithm to learn this policy under unknown dynamics and partial observability. The algorithm integrates adaptive exploration, online estimation of Markovian dynamics, and belief-state tracking to enable dynamic arm selection. We establish a finite-time regret bound and show that MLRB achieves logarithmic regret with respect to the myopic genie under appropriate conditions. Simulation results show that MLRB significantly outperforms state-of-the-art methods, validating the effectiveness of our approach.
    \end{abstract}    
    
    \begin{IEEEkeywords}
    Multi-armed bandit (MAB), restless MAB (RMAB), decision making, statistical inference, online learning.
    \end{IEEEkeywords}
    
    \section{Introduction}

\subsection{Background and Related Work}

\IEEEPARstart{M}{ulti-armed} bandit (MAB) and restless multi-armed bandit (RMAB) problems
\cite{lai1985asymptotically, auer2002finite, lattimore2020bandit} arise in numerous signal processing and learning-driven systems, including dynamic spectrum access and cognitive radio \cite{zhao2007survey, zafaruddin2019distributed, bande2019adversarial,  zafaruddin2019multiagent, gafni2022distributed, cohen2024sinr}, federated learning over unreliable communication links \cite{gafni2022federated, yan2022federated, ami2023client, peleg2025pause, ami2025client, paz2026federated, melamud2026federated}, adaptive resource allocation \cite{bistritz2018distributed, li2022efficient, georgiades2026enhanced}, communication networks \cite{amar2023online, busacca2025distributed, didi2026distributed}, clinical decision making \cite{atan2015data, mate2021efficient}, and recommendation systems with evolving user preferences \cite{elena2021survey, kulkarni2020context, gafni2022learning}.
RMAB problems \cite{whittle1988restless, tekin2011adaptive, liu2013learning, tekin2012online,  gafni2020learning} generalize classical MAB models: unlike the classical MAB, where the states of passive arms remain frozen, in the RMAB setting the state of each arm, whether selected or not, evolves over time. 

From a signal processing perspective, RMAB models naturally capture communication and sensing systems that operate under uncertainty and partial observability. A prominent example is \emph{cognitive radio} and dynamic spectrum access, where a transmitter repeatedly selects one channel to access, observes its instantaneous quality, and receives a reward (e.g., throughput or packet success), while the quality of all channels evolves over time according to unknown dynamics. Similar formulations arise in adaptive beam or antenna selection, opportunistic sensing, and online resource allocation in time-varying wireless networks, where only a subset of system states can be observed at each time step. In such systems, learning reliable models of the underlying dynamics and maintaining belief states are core signal processing tasks that are tightly coupled with sequential decision making.

In this paper, we consider an RMAB problem with unknown arm dynamics. At each time step, a player selects one of $K$ arms, referred to as the active arm, observes its state, and receives a reward drawn from a finite set, while the states of both active and passive arms evolve according to unknown Markovian dynamics. Computing the optimal policy for RMABs is PSPACE-hard in general, even when the transition model is known \cite{papadimitriou1994complexity}. As a result, practical system design often relies on tractable decision rules that trade off optimality for computational and implementation simplicity.

A widely used class of such decision rules is \emph{myopic policies}, which select actions based solely on immediate expected rewards and ignore the impact of current actions on future rewards. Despite their simplicity, myopic policies with \emph{known dynamics} (i.e., transition probabilities) have been shown to be optimal in a variety of structured settings, particularly in communication     and sensing problems. For example, under positively correlated two-state Markovian channels \cite{Zhao2007Structure, Zhao2008Myopic, Ahmad2009Optimality, Ahmad2009Multi}, in a model where the player receives a unit reward for each channel observed in a good state, myopic channel selection is provably optimal. In \cite{Wang2011Optimality}, a family of regular reward functions satisfying axioms of symmetry, monotonicity, and decomposability was introduced, and optimality conditions for the myopic policy were established for this family of reward functions; these results were later generalized to imperfect sensing \cite{wang2013optimality}. In our previous work, optimality conditions for the myopic policy were also derived under arm activation constraints \cite{cohen2014restless}.

In contrast, when the dynamics of the arms are \emph{unknown}, learning-based approaches are required. In classical MAB problems with i.i.d.\ or rested Markovian rewards, selecting the arm with the highest expected reward is known to be optimal up to an additive constant \cite{auer2002finite, anantharam1987asymptotically}. However, in restless bandits with unknown dynamics, most existing works evaluate performance using \emph{weak regret}, defined relative to a genie that always selects the arm with the highest stationary expected reward \cite{tekin2012online, liu2013learning, gafni2020learning}. While tractable, this benchmark compares against a fixed action and does not capture the performance loss relative to dynamic decision rules that adapt to evolving system states.

\subsection{Main Results}

In this work, we adopt a fundamentally different performance benchmark that captures the ability of a learning policy to adapt its decisions to the evolving states of the arms. Specifically, we define regret with respect to a \emph{myopic genie} that knows the true transition probabilities and follows the myopic policy. This benchmark measures the loss relative to a dynamic strategy that selects the best arm at each time step based on the current belief state, rather than converging to a single arm. In structured settings where the myopic policy is optimal, this regret notion coincides with standard regret, while more generally it provides a meaningful and tractable objective for learning in restless environments.

Learning to implement the myopic policy under unknown dynamics poses significant challenges. Accurate action selection requires reliable estimation of the arms' transition probabilities and maintenance of belief states under partial observability. Moreover, in restless environments, transition estimation necessitates consecutive observations of the same arm, which fundamentally constrains exploration strategies. These challenges create a nontrivial exploration-exploitation trade-off that is not addressed by standard bandit algorithms. Our main contributions are summarized below.


\noindent
\textbf{i) Myopic-genie regret formulation:} We formulate the learning problem with respect to a myopic genie that has full knowledge of the underlying transition dynamics. Unlike weak regret, which measures the performance loss relative to the best fixed arm, the proposed regret formulation captures the performance loss relative to a dynamic, belief-dependent decision rule. In structured settings where the myopic policy is optimal, the proposed regret notion coincides with regret against the optimal policy. More generally, it provides a meaningful learning objective that balances the benefits of dynamic decision making with computational tractability. This learning objective is particularly relevant to communication and sensing systems, where myopic policies are widely used due to real-time and computational constraints.

\noindent
\textbf{ii) Algorithm development:} We develop the Myopic Learning for Restless Bandits (MLRB) algorithm, which integrates online estimation of transition dynamics, belief-state tracking, and sequential decision making within a unified exploration-exploitation framework. During exploration, MLRB adaptively allocates consecutive sampling periods to arms according to the number of observed transitions from each state, ensuring sufficient information to estimate all rows of their transition matrices. During exploitation, the algorithm uses the estimated transition matrices to maintain belief states and infer the myopic action. The exploration mechanism is designed to account for the Markovian nature of the observations and the fact that the time required to collect transition samples depends on the underlying dynamics. Unlike existing approaches designed to minimize weak regret, MLRB does not aim to converge to a fixed arm but rather learns to adapt its arm selections to the evolving system state. Furthermore, the algorithm operates through arm-wise transition estimation and belief updates, avoiding the need to solve a high-dimensional partially observable Markov decision process.

\noindent
\textbf{iii) Performance analysis and evaluation:} We analyze the performance of MLRB theoretically, establish a finite-time regret bound, and show that it achieves logarithmic regret with respect to the myopic genie under appropriate conditions. Furthermore, the finite-time analysis provides explicit bounds on the regret in terms of key system parameters, including the number of arms, the sizes of their state spaces, and the mixing properties of the underlying Markov chains. We further evaluate the performance of MLRB numerically through extensive simulations in a dynamic spectrum access setting. The results validate the theoretical findings and demonstrate that MLRB substantially outperforms existing approaches designed to minimize weak regret, achieving higher long-term average transmission rates by adapting its channel selections to the evolving channel conditions.

\section{System Model and Problem Formulation} \label{sec:problem-formulation}

We consider an RMAB problem with $K$ arms, indexed by $\{1, \ldots, K\} \triangleq \calK$. Each arm $k \in \calK$ evolves according to a finite-state homogeneous Markov chain with state space $\calS^{(k)}$, where $S^{(k)} \triangleq |\calS^{(k)}|$. Let $\calS = \calS^{(1)} \times \cdots \times \calS^{(K)}$ denote the joint state space. The state of arm $k$ at time $t$ is denoted by $X_t^{(k)} \in \calS^{(k)}$.

If arm $k$ is selected and its state is $s \in \calS^{(k)}$, the learner receives a reward $r^{(k)}(s) \in \mathbb{R}$. We denote the reward vector of arm $k$ as
\[
\mathbf{r}^{(k)} = \big[r^{(k)}(1), r^{(k)}(2), \ldots, r^{(k)}(S^{(k)})\big]^{\intercal} \in \mathbb{R}^{S^{(k)}}.
\]

Each arm $k$ evolves according to an unknown transition matrix $\mathbf{P}^{(k)} \in \mathbb{R}^{S^{(k)} \times S^{(k)}}$, where $P^{(k)}(i,j)$ denotes the probability of transitioning from state $i$ to state $j$. The state evolution is given by
\begin{equation}
    X_{t+1}^{(k)} \sim \mathbf{P}^{(k)}\!\big(X_t^{(k)}, \cdot\big), \quad \forall k \in \calK,
\end{equation}
meaning that the next state of arm $k$ is drawn according to the $X_t^{(k)}$-th row of $\mathbf{P}^{(k)}$.
We assume that the arms evolve independently of one another and that their initial states are independent.
Throughout, we consider the restless setting, where all arms evolve simultaneously at each time step regardless of whether they are selected. Let $\Delta(\calS^{(k)})$ denote the probability simplex over $\calS^{(k)}$.

We assume that all arms are uniformly ergodic \cite{tekin2011adaptive}: for every $k \in \calK$, there exist $\rho_k \in (0,1]$ and a distribution $\nu^{(k)} \in \Delta(\calS^{(k)})$ such that
\begin{equation} \label{eq:doeblin}
    P^{(k)}(s,\cdot) \geq \rho_k\,\nu^{(k)}(\cdot), \qquad \forall s \in \calS^{(k)}.
\end{equation}
Let $T_{ij}^{(k)}$ be the hitting time of state $j$ starting
from state $i$ for arm $k$.
Let $\rho_{\min} \triangleq \min_{k \in \calK} \rho_k$, $S_{\max} \triangleq \max_{k \in \calK} S^{(k)}$, $R_{\max} \triangleq \max_{k \in \calK} \|\mathbf{r}^{(k)}\|_{\infty}$, and $T_{\max}\triangleq 1+\max_{k\in\calK,\,i,j\in\calS^{(k)}}\mathbb{E}[T_{ij}^{(k)}]$, and define
\begin{equation}
    L \triangleq \frac{6(R_{\max} S_{\max})^2}{\rho_{\min}^2}.
\end{equation}
We assume $T_{\max}<\infty$, as holds for finite irreducible arms.

At each time step $t$, the learner selects one arm $A_t \in \calK$, all arms transition to $X_{t+1}^{(k)}$, and the learner observes the state of the chosen arm $X_{t+1}^{(A_t)}$. The states of non-selected arms remain hidden, resulting in a \textit{partially observable} setting. The learner maintains a belief vector $\boldsymbol{\beta}_t^{(k)} \in \Delta(\calS^{(k)})$, where $\beta_t^{(k)}(s)$ is the probability, conditioned on the action-observation history and the initial distribution, that arm $k$ is in state $s \in \calS^{(k)}$ at time $t$.

The belief vector serves as a sufficient statistic for decision making in partially observable settings \cite{smallwood1973optimal}. Belief updates (defined in Section~\ref{sec:algorithm}) depend on the transition matrices $\{\mathbf{P}^{(k)}\}$ and are exact only under full knowledge of the transition dynamics, as assumed by the genie benchmark.

We define the expected one-step lookahead (i.e., immediate) reward for arm $k$ at time $t+1$ based on the belief at time $t$:
\begin{equation} \label{eq:expected_reward}
    \mu_{t+1}^{(k)} \triangleq \sum_{s \in \calS^{(k)}} \beta_t^{(k)}(s)
    \left(\sum_{j \in \calS^{(k)}} P^{(k)}(s,j)\, r^{(k)}(j)\right).
\end{equation}
Equivalently, in vector form,
\begin{equation} \label{eq:expected_reward_vector}
    \mu_{t+1}^{(k)} = \boldsymbol{\beta}_t^{(k)\intercal} \mathbf{P}^{(k)} \mathbf{r}^{(k)}.
\end{equation}

A myopic rule selects the arm with the highest expected immediate
reward at the next time step, based on the current belief vectors:
\begin{equation} \label{eq:myopic_action}
    A_t^{\mathrm{myopic}}\in\arg\max_{k\in\calK}\mu_{t+1}^{(k)},
\end{equation}
where the expected rewards in this expression are computed using the
myopic policy's current belief vectors.\footnote{In case of ties, the policy selects the arm with the smallest index.}

The \emph{genie policy} (our benchmark) applies the myopic rule with
access to the true transition matrices $\{\mathbf P^{(k)}\}$, allowing
it to compute exact belief states and expected rewards. The
\emph{learner}, in contrast, does not know the transition probabilities
and must estimate them from experience, leading to approximate belief
updates and action selection.

We now formally define the regret. Let
$b_1=(\boldsymbol\beta_1^{(1)},\ldots,\boldsymbol\beta_1^{(K)})$
denote the initial belief. For a policy $\pi$, let $A_t^\pi$
denote its action at time $t$. Its expected cumulative reward over
$T$ rounds, starting from belief $b_1$, is
\[
    J_\pi(T;b_1)\triangleq\mathbb E_{\pi,b_1}\!\left[
       \sum_{t=1}^T r^{(A_t^\pi)}\!\big(X_{t+1}^{(A_t^\pi)}\big)\right],
\]
where the expectation is over the initial states distributed according
to $b_1$, the arm transitions, and any randomization of policy $\pi$.
The regret of $\pi$ relative to the myopic policy is
\begin{equation}
    R_\pi(T)\triangleq J_{\mathrm{myopic}}(T;b_1)-J_\pi(T;b_1).
    \label{eq:regret}
\end{equation}
Thus, \(R_\pi(T)\) quantifies the performance loss incurred while learning the unknown transition probabilities, relative to a myopic genie with full knowledge of the model. Sublinear regret implies that the learner’s expected average performance asymptotically approaches that of the myopic benchmark.


\section{The Myopic Learning for Restless Bandits (MLRB) Algorithm} \label{sec:algorithm}

We propose a learning algorithm for restless multi-armed bandits with unknown transition dynamics and partial observability. The objective is to learn to act according to the \emph{myopic policy}, which selects the arm with the highest expected one-step reward. The key challenge is to estimate transition probabilities and beliefs accurately while ensuring low regret in a dynamic and partially observable setting.

The MLRB algorithm is designed to address several challenges inherent to the RMAB framework. First, the transition dynamics of each arm are unknown, requiring online estimation of the transition matrices $\{\mathbf{P}^{(k)}\}_{k \in \calK}$. Second, the problem is partially observable: at each time step, the learner observes only the state of the selected arm $A_t$, while the states of all other arms remain hidden. Third, the system is restless, meaning that all arms evolve at every time step regardless of selection. Finally, reliable estimation of transition matrices requires observing consecutive transitions of the same arm, which imposes constraints on the exploration strategy.

To address these challenges, MLRB alternates between two phases. In the \emph{exploration phase}, the learner selects arms to collect sufficient transition data for accurate estimation of the dynamics. In the \emph{exploitation phase}, it uses the current estimates of the transition matrices and belief states to act greedily according to the estimated myopic policy. Striking a principled balance between these phases is central to minimizing the regret. That is, on the one hand, the learner must explore each arm sufficiently to estimate its transition dynamics across all states. On the other hand, it must exploit the knowledge gained to follow the myopic policy and reduce the regret. Algorithm~\ref{alg:mlrb} summarizes the complete MLRB procedure, and we next describe its key components in detail.

\begin{algorithm}[!t]
\small
\setlength{\lineskip}{0pt}
\setlength{\lineskiplimit}{0pt}
\renewcommand{\baselinestretch}{1.0}\selectfont

\caption{Myopic Learning for Restless Bandits (MLRB)}
\label{alg:mlrb}
\begin{algorithmic}[1]
\REQUIRE Arms $\calK = \{1, \ldots, K\}$, state spaces $\{\calS^{(k)}\}$, reward vectors $\{\mathbf{r}^{(k)}\}$, exploration parameter $c > 0$
\ENSURE Sequence of arm selections $\{A_t\}_{t=1}^T$
\STATE Initialize counts $C_k(i) \gets 0$, $N_k(i,j) \gets 0$, $\forall k \in \calK,\, i,j \in \calS^{(k)}$
\STATE Initialize beliefs $\hat{\beta}_1^{(k)}(s) \gets 1/S^{(k)}$, $\forall k \in \calK,\, s \in \calS^{(k)}$
\STATE Initialize transitions $\hat{P}^{(k)}(i,j) \gets 1/S^{(k)}$, $\forall k \in \calK,\, i,j \in \calS^{(k)}$
\STATE Initialize $A_0 \gets 0$ and $k_{\mathrm{exp}}\gets0$ \textit{// no arm selected}
\FOR{$t = 1,2,\ldots,T$}
    \STATE $\mathcal D_t\gets\{k\in\calK:\exists i,\ C_k(i)\le c\log(t)\}$
    \IF{$\mathcal D_t\ne\varnothing$}
    \STATE \textit{// Exploration:}
        \STATE If $k_{\mathrm{exp}}\notin\mathcal D_t$, set $k_{\mathrm{exp}}\gets\min\mathcal D_t$
        \STATE Select $A_t\gets k_{\mathrm{exp}}$
        \STATE Observe $X_{t+1}^{(A_t)}$
        \IF{$A_t = A_{t-1}$}
            \STATE $C_{A_t}\!\big(X_t^{(A_t)}\big) \gets C_{A_t}\!\big(X_t^{(A_t)}\big) + 1$
            \STATE $N_{A_t}\!\big(X_t^{(A_t)},X_{t+1}^{(A_t)}\big) \gets N_{A_t}\!\big(X_t^{(A_t)},X_{t+1}^{(A_t)}\big) + 1$
            \STATE Update $\hat{P}^{(A_t)}(i,j) \gets N_{A_t}(i,j)/C_{A_t}(i)$, $\ \forall i,j$ with $C_{A_t}(i)>0$
        \ENDIF
    \ELSE
    \STATE \textit{// Exploitation:}
        \STATE $k_{\mathrm{exp}}\gets0$
        \FOR{$k \in \calK$}
            \STATE $\hat{\mu}_{t+1}^{(k)} \gets \hat{\beta}_t^{(k)\top} \hat{\mathbf{P}}^{(k)} \mathbf{r}^{(k)}$
        \ENDFOR
        \STATE $A_t \leftarrow \min\left(\arg\max_{k\in\mathcal{K}} \hat{\mu}_{t+1}^{(k)}\right)$
        \STATE Observe $X_{t+1}^{(A_t)}$
    \ENDIF
    \FOR{$k \in \calK$}
    \STATE \textit{// Belief update (belief over $X_{t+1}$):}
        \IF{$k = A_t$}
            \STATE $\hat{\beta}_{t+1}^{(k)} \gets \mathbf{e}_{X_{t+1}^{(k)}}$ \textit{// observation collapse}
        \ELSE
            \STATE $\hat{\beta}_{t+1}^{(k)} \gets \hat{\mathbf{P}}^{(k)\top} \hat{\beta}_t^{(k)}$ \textit{// unobserved evolution}
        \ENDIF
    \ENDFOR
\ENDFOR
\RETURN Sequence $\{A_t\}_{t=1}^T$
\end{algorithmic}
\end{algorithm}

For conciseness, Algorithm~\ref{alg:mlrb} suppresses the time index: $C_k(i)$, $N_k(i,j)$, and $\hat{P}^{(k)}(i,j)$ denote the current values of $C_t^{(k)}(i)$, $N_t^{(k)}(i,j)$, and $\hat{P}_t^{(k)}(i,j)$, respectively.

\subsection{Exploration Phase}
\subsubsection{Transition Matrix Estimation}
Transition probabilities are estimated via maximum likelihood estimation. Let $N_t^{(k)}(i,j)$ denote the number of observed exploration transitions from state $i$ to $j$ for arm $k$ before round $t$, and let $C_t^{(k)}(i)=\sum_j N_t^{(k)}(i,j)$ denote the corresponding predecessor count. For $C_t^{(k)}(i) > 0$, the estimated transition probabilities (available at the beginning of round $t$) are
\begin{equation}
    \hat{P}_t^{(k)}(i,j) = \frac{N_t^{(k)}(i,j)}{C_t^{(k)}(i)},
    \quad \forall i,j \in \calS^{(k)}.
\end{equation}

To observe a one-step transition $X_t^{(k)} \to X_{t+1}^{(k)}$, arm $k$ must be selected in two consecutive rounds, i.e., $A_{t-1}=A_t=k$. In this case, $X_t^{(k)}$ is observed at round $t-1$ and $X_{t+1}^{(k)}$ is observed at round $t$, and if round $t$ is an exploration round, the counters are updated as:
\begin{align}
    C_{t+1}^{(k)}(X_t^{(k)}) &\gets C_t^{(k)}(X_t^{(k)}) + 1, \\
    N_{t+1}^{(k)}(X_t^{(k)},X_{t+1}^{(k)}) &\gets N_t^{(k)}(X_t^{(k)},X_{t+1}^{(k)}) + 1.
\end{align}

\subsubsection{Exploration Condition}
To ensure sufficient exploration, MLRB enforces the following rule:
at time $t$, if there exists an arm $k$ and state $i \in \calS^{(k)}$ such that $C_t^{(k)}(i) \leq c \log(t)$ for some constant $c>0$ (defined in Sec.~\ref{sec:Performance}), the algorithm enters an exploration phase and repeatedly selects arm $k$ until all state visit counts satisfy $C_t^{(k)}(i) > c \log(t)$. Once this holds for all arms and states, the algorithm returns to exploitation.

\subsection{Exploitation Phase}
\label{ssec:exploitation}

After sufficient exploration, the algorithm enters the exploitation phase. At each time step, the algorithm maintains an estimated belief vector $\hat{\boldsymbol{\beta}}_t^{(k)} \in \Delta(\calS^{(k)})$ representing the distribution of $X_t^{(k)}$ conditioned on the action-observation history and the estimated transition matrices. This phase consists of two main steps.

\subsubsection{Myopic Action Selection}

Using the current beliefs at the beginning of round $t$, the algorithm selects the arm that maximizes the estimated one-step expected reward:
\begin{equation}
    A_t \in \arg\max_{k \in \calK} \hat{\mu}_{t+1}^{(k)},
\end{equation}
where
\begin{equation}
    \hat{\mu}_{t+1}^{(k)}
    = \hat{\boldsymbol{\beta}}_t^{(k)\top} \hat{\mathbf{P}}_t^{(k)} \mathbf{r}^{(k)}.
\end{equation}
In case of ties, the algorithm selects the arm with the smallest index\footnote{For the purpose of the regret analysis, we consider a slight refinement of this exploitation rule to account for possible ties in the true expected rewards, as detailed in Appendix~\ref{app:theorem-proof}.}.

This corresponds to applying the myopic policy with the current estimates of transition dynamics and belief states.

\subsubsection{Belief State Updates}
After the learner selects $A_t$, the arms transition and the learner
observes $X_{t+1}^{(A_t)}$. The beliefs are then updated as follows.

\textbf{Observed arm $A_t$:}
\begin{equation}
    \hat{\boldsymbol{\beta}}_{t+1}^{(A_t)} \gets \mathbf{e}_{X_{t+1}^{(A_t)}},
\end{equation}
where $\mathbf{e}_s$ is the unit vector in $\mathbb{R}^{S^{(k)}}$ with a 1 at position $s$ and 0 elsewhere.

\textbf{Unobserved arms $k \neq A_t$:}
\begin{equation}
    \hat{\boldsymbol{\beta}}_{t+1}^{(k)} \gets \hat{\mathbf{P}}_t^{(k)\top} \hat{\boldsymbol{\beta}}_t^{(k)}.
\end{equation}

\providecommand{\chg}[1]{\textcolor{red}{#1}}
\providecommand{\chgon}{\color{red}}
\providecommand{\chgoff}{\color{black}}

\subsection{Computational Complexity}

An important feature of MLRB is its computational tractability. Since the arms evolve independently, transition estimation and belief-state updates are performed separately for each arm, avoiding the need to maintain a belief vector over the joint system state space. For arm $k$, updating the belief vector and computing its immediate expected reward require at most $O((S^{(k)})^2)$ operations. Hence, the overall computational complexity per round is $O(\sum_{k=1}^{K}(S^{(k)})^2)$, which is upper bounded by $O(KS_{\max}^2)$. Similarly, storing the transition counts, estimated transition matrices, and belief vectors requires $O(KS_{\max}^2)$ memory. Thus, for a fixed number of states per arm, both the computational complexity and memory requirements scale linearly with the number of arms. This property makes MLRB particularly attractive for large-scale communication and sensing systems requiring real-time sequential decision making.

\section{Performance Analysis} \label{sec:Performance}

We first present a regret decomposition in
Lemma~\ref{lemma:regret-decomposition}. We then state two
further lemmas that bound the number of exploration rounds
and the belief estimation error, respectively. Together,
these results yield the logarithmic regret bound in
Theorem~\ref{theorem:logarithmic-bound}. We conclude with
a discussion of the bound and the assumptions.

In this section, $\mu_{t+1}^{(k)}$ denotes the expected reward
conditional on the learner's action-observation history.
The regret decomposition compares the learner's reward with that of the
myopic action evaluated using the learner's history, then accounts for
the genie's different observation history. Let $\mathcal B_0$ be the set
of true beliefs reachable from $b_1$ under any policy. We assume that
there exists $H_m<\infty$ such that, for every $T\ge1$ and
$b,b'\in\mathcal B_0$,
\begin{equation}\label{eq:myopic-reward-span}
\left|J_{\mathrm{myopic}}(T;b)-J_{\mathrm{myopic}}(T;b')\right|\le H_m.
\end{equation}
For arm $k$, define its myopic suboptimality gap at time $t$ as
\begin{equation}
    \Delta_t^{(k)} \triangleq
    \max_{j\in\calK}\mu_{t+1}^{(j)}-\mu_{t+1}^{(k)},
\end{equation}
and let $k_t^\star$ be the smallest-index arm maximizing $\mu_{t+1}^{(k)}$.
\begin{lemma}\label{lemma:regret-decomposition}
For every $T\ge1$,
\begin{equation}\label{eq:regret-decomposition}
R_{\mathrm{MLRB}}(T)\le\mathbb E\!\left[\sum_{t=1}^T
 (\Delta_t^{(A_t)}+H_m)\mathbf1\{A_t\ne k_t^\star\}\right].
\end{equation}
\end{lemma}
\noindent
\textbf{Proof.} The proof is given in App.~\ref{app:regret-decomposition-proof}.

The gap term accounts for the immediate reward loss along the
learner's history, while the $H_m$ term accounts for
cumulative reward differences arising from the different observation
histories. 
It therefore suffices to bound the number of actions
that differ from $k_t^\star$ during exploration and exploitation.
The next lemma bounds the number of exploration rounds.

\begin{lemma} \label{lemma:exploration-rounds-bound}
Let $N_{T,O}^{(k)}$ denote the number of exploration rounds in which
arm $k$ is selected by time $T$. Then
\begin{equation}
    \mathbb{E}[N_{T,O}^{(k)}]
    \leq (S^{(k)}+1)\big(\lfloor c\log T\rfloor+1\big)(T_{\max}+1).
\end{equation}
\end{lemma}
\noindent
\textbf{Proof.} The proof is given in App.~\ref{app:exploration-rounds-proof}.

In the following analysis, we use the refined exploitation rule specified in Eq. \eqref{eq:estimated-tie-rule} to account for possible ties in the true expected rewards, as discussed in Section \ref{ssec:exploitation}. During exploitation, an action different from $k_t^\star$ can occur only
if an estimated transition matrix or belief deviates sufficiently from its true value.
We assume that there exists a
deterministic $\Delta_{\min}>0$ (independent of $T$) such that, almost surely, for every $t$
and $k$, $\Delta_t^{(k)}=0$ or $\Delta_t^{(k)}\geq\Delta_{\min}$, and we fix the exploration coefficient as
\begin{equation} \label{eq:exploration-coefficient}
    c\triangleq\frac{16L}{\Delta_{\min}^2}
    =\frac{96(R_{\max}S_{\max})^2}
    {\rho_{\min}^2\Delta_{\min}^2}.
\end{equation}
We next bound the belief estimation error
in terms of the transition-matrix estimation error.

\begin{lemma} \label{lemma:belief-estimation}
At any exploitation time $t$, the belief estimation error of every arm
$k\in\calK$ satisfies
\begin{equation} \label{eq:belief_bound_t2}
    \|\hat{\boldsymbol{\beta}}_t^{(k)}
      -\boldsymbol{\beta}_t^{(k)}\|_1
    \leq \frac{1}{\rho_k}
    \|\hat{\mathbf P}_t^{(k)}-\mathbf P^{(k)}\|_{\infty,1},
\end{equation}
where $\|\mathbf M\|_{\infty,1}\triangleq\max_i\sum_j|M(i,j)|$.
\end{lemma}
\noindent
\textbf{Proof.} The proof is given in App.~\ref{app:belief-estimation-proof}.

Let $E_t$ denote the event that MLRB exploits at time $t$.
To bound the transition-matrix estimation error, we apply
Hoeffding's inequality and a union bound over all arms and
matrix entries. Combining this bound with
Lemma~\ref{lemma:belief-estimation} and the choice of $c$ in
Eq.~\eqref{eq:exploration-coefficient} yields, for every arm $k$,
\begin{equation} \label{eq:exploitation-error}
    \mathbb{P}\!\left(A_t=k,\,A_t\ne k_t^\star,\,E_t\right)
    \leq 2K S_{\max}^2\,t^{-2}.
\end{equation}
Consequently, the expected number of such exploitation
rounds on each arm is at most $2K S_{\max}^2\sum_{t\geq1}t^{-2}=\pi^2K S_{\max}^2/3$,
\textit{independently of $T$}. Combining the exploration and exploitation bounds
gives the following finite-time guarantee.

Let $\bar{\Delta}^{(k)}$ denote the essential supremum of
$\Delta_t^{(k)}$ over time.

\begin{theorem} \label{theorem:logarithmic-bound}
Under the assumptions above, for every $T\geq1$, the regret of MLRB
is upper bounded by
\begin{align}
    R_{\mathrm{MLRB}}(T)&\leq\sum_{k=1}^K(\bar\Delta^{(k)}+H_m)
       \Big[(S^{(k)}+1)(T_{\max}+1)\notag\\
       &\qquad\times\big(\lfloor c\log T\rfloor+1\big)
       +\frac{\pi^2K S_{\max}^2}{3}\Big].
    \label{eq:regret-upper-bound}
\end{align}
In particular, $R_{\mathrm{MLRB}}(T)=\mathcal{O}(\log T)$.
\end{theorem}
\noindent
\textbf{Proof.} The proof is given in App.~\ref{app:theorem-proof}.

\textbf{Discussion of the regret bound:}
Theorem~\ref{theorem:logarithmic-bound} provides a clean
characterization of the regret of MLRB. The logarithmic
dependence on $T$ matches the classical gap-dependent order
for stochastic multi-armed bandit problems; see, e.g.,
\cite{lattimore2020bandit}.
Moreover, the bound explicitly shows how the
regret scales with the underlying system parameters, as discussed next. 

The logarithmic term comes from the exploration rounds: for each arm, MLRB must collect on the order of $c\log T$ transition samples from each state in order to estimate the corresponding row of the
transition matrix with sufficiently high confidence. The factor
$T_{\max}+1$ captures the expected time needed to revisit a given state
while consecutively sampling an arm; hence, slowly mixing chains require
longer exploration episodes. Through $c$, the bound depends on
$1/\Delta_{\min}^2$, which is the gap-dependent price of
distinguishing the best myopic arm from competing arms, and on
$R_{\max}^2$, which reflects the conversion of transition-estimation
error into reward-estimation error. The factor $1/\rho_{\min}^2$ arises
because errors in the transition estimates also affect the belief-state
updates: weaker uniform ergodicity implies weaker contraction of belief
errors (Lemma~\ref{lemma:belief-estimation}), and therefore requires
more accurate transition estimates. The polynomial dependence on
$S_{\max}$ comes from estimating all rows of the transition matrices and
applying union bounds over state pairs. Finally, the second,
time-independent term in Eq.~\eqref{eq:regret-upper-bound} reflects the
fact that, after sufficient exploration, the probability of selecting a
different arm from $k_t^\star$ decays quadratically in time
(Eq.~\eqref{eq:exploitation-error}). 

\textbf{Discussion of the assumptions:}
The uniform ergodicity assumption is standard in Markovian multi-armed
bandits, as it ensures meaningful regret guarantees by providing uniform
mixing properties across states \cite{tekin2011adaptive,narasimha2025model}.
This assumption can be relaxed to mere ergodicity together with explicit
bounds on the mixing times \cite{karthik2021detecting}, requiring a
modified analysis and different problem-dependent constants; however,
such a relaxation does not affect the leading regret order. Equation~\eqref{eq:myopic-reward-span} bounds the effect of the initial
belief on the myopic policy's cumulative expected reward uniformly over
the horizon. Related bounds appear in regret analyses of partially
observed restless bandits~\cite{jung2019nonepisodic}, fully observed
Whittle policies~\cite{akbarzadeh2024learning}, and identical two-state
channels~\cite[Lemma~2]{dai2011non}. 
We also note that the theoretical tuning of $c$ relies on known lower
bounds on $\rho_{\min}$ and on the minimal positive gap $\Delta_{\min}$. Similar
requirements appear in several non-stationary bandit settings
\cite{yu2009piecewise, vakili2013deterministic}. When no such knowledge
is available, the fixed coefficient $c$ can be replaced by a sequence
$c(t)$ that grows to infinity arbitrarily slowly, which eventually
exceeds the required value and yields regret of order $c(T)\log T$,
i.e., arbitrarily close to logarithmic~\cite{vakili2013deterministic}.

\providecommand{\tbd}[1]{\textcolor{red}{[#1]}}

\section{Simulation Results}
\label{sec:simulations}

We evaluate MLRB in a cognitive radio (dynamic spectrum access) scenario,
where a secondary user repeatedly selects one of $K$ wireless channels at
each time slot to transmit over.

\subsection{Channel Model}

We consider a block-fading channel model, where the channel response of
channel $k$ at time slot $t$ is given by
\begin{equation}\label{eq:channel}
    h^{(k)}(t) = a^{(k)}(t)\,e^{j\phi^{(k)}(t)},
\end{equation}
where $a^{(k)}(t)$ denotes the channel magnitude and $\phi^{(k)}(t)$
denotes the phase. The channel remains constant within each time slot
and varies between slots according to a Markovian fading process.
Following the finite-state Markov channel (FSMC)
model~\cite{wang1995finite}, the range of channel gain values is
partitioned into $S$ intervals, each corresponding to a channel quality
state. The signal-to-noise ratio (SNR) at state $s$ is fixed at a representative level, and the
reward is the achievable transmission rate over a bandwidth $B$,
\begin{equation}
    r^{(k)}(s) = B\log_2\!\left(1 + \mathrm{SNR}_s\right),
\end{equation}
with $B=20$\,MHz, so that rewards are measured in Mbps.
The SNR range is quantized into $S$ levels, one representative SNR value for each channel quality state. The transition probabilities between states reflect the temporal
correlation of the fading process and are unknown to the learner.

Since only the selected channel is observed at each time slot while all
channels evolve simultaneously, the system naturally gives rise to a
restless and partially observable RMAB. Experiment~2 runs for
$T = 2\times 10^{6}$ time slots and all other experiments for
$T = 3\times 10^{6}$ slots. Results are averaged over $20$ independent
Monte Carlo runs. MLRB uses the exploration coefficient $c=100$. The theoretical
value of $c$ in Theorem~\ref{theorem:logarithmic-bound} is derived from
worst-case concentration bounds and is conservative; a smaller,
empirically chosen $c$ suffices in practice.
The normalized cumulative regret $R(t)/\log(t)$ is used to validate
Theorem~\ref{theorem:logarithmic-bound}: stabilization at a constant
value confirms logarithmic growth of $R(t)$.

\textbf{Implementation without re-exploration.}
Algorithm~\ref{alg:mlrb} re-enters exploration during the exploitation
period whenever the growing threshold $c\log(t)$ exceeds some visit count
$C_t^{(k)}(i)$. In the simulations we use a simplified implementation:
MLRB runs the initial exploration phase exactly as in
Algorithm~\ref{alg:mlrb}, i.e., until $C_t^{(k)}(i) > c\log(t)$ for all
channels $k$ and states $i$, and then exploits for the remainder of the
horizon without re-entering exploration. Since the horizon is finite,
this choice separates the exploration and exploitation phases clearly and
allows the convergence of the reward to be observed within the simulated
horizon. Its effect on the estimates is small: if the initial phase ends
at time $t_0$, the full algorithm would additionally raise every count
from $c\log t_0$ to at most $c\log T$. In the benchmark setting,
$\log T/\log t_0 \approx 1.2$, so the transition estimates used during
exploitation are based on at least $83\%$ of the samples the full
algorithm would collect by time $T$. The ratio $\log T/\log t_0$ is closer to one in the more slowly mixing and larger settings, where exploration lasts longer, and is
larger only for the smallest configurations, where the exploration phase
is short and its contribution to the regret is negligible.

\subsection{Experiment 1: Comparison with State-of-the-Art}

We consider $K = 10$ channels, each with $S = 5$ quality states, and
compare MLRB against the following algorithms:
\begin{itemize}
\item \textbf{ASR}~\cite{gafni2020learning}: the adaptive sequencing rule
is a state-of-the-art approach for minimizing weak regret in RMABs. It
dynamically estimates the exploration rates needed to learn each arm
efficiently and balances exploration and exploitation accordingly,
converging to the arm with the highest stationary mean reward.
\item \textbf{TEEG}~\cite{dabney2021temporally}: temporally-extended
$\epsilon$-greedy. With probability $\epsilon=0.05$ it enters an
exploration phase in which a randomly selected channel is repeatedly
selected for a random number of consecutive slots, and otherwise selects
the channel with the highest empirical average rate.
\item \textbf{Random}: selects a channel uniformly at random at every
slot, serving as a naive baseline.
\end{itemize}
All regrets are measured with respect to the myopic genie of
Eq.~\eqref{eq:regret}.

\begin{figure}[!t]
    \centering
    \includegraphics[width=\columnwidth]{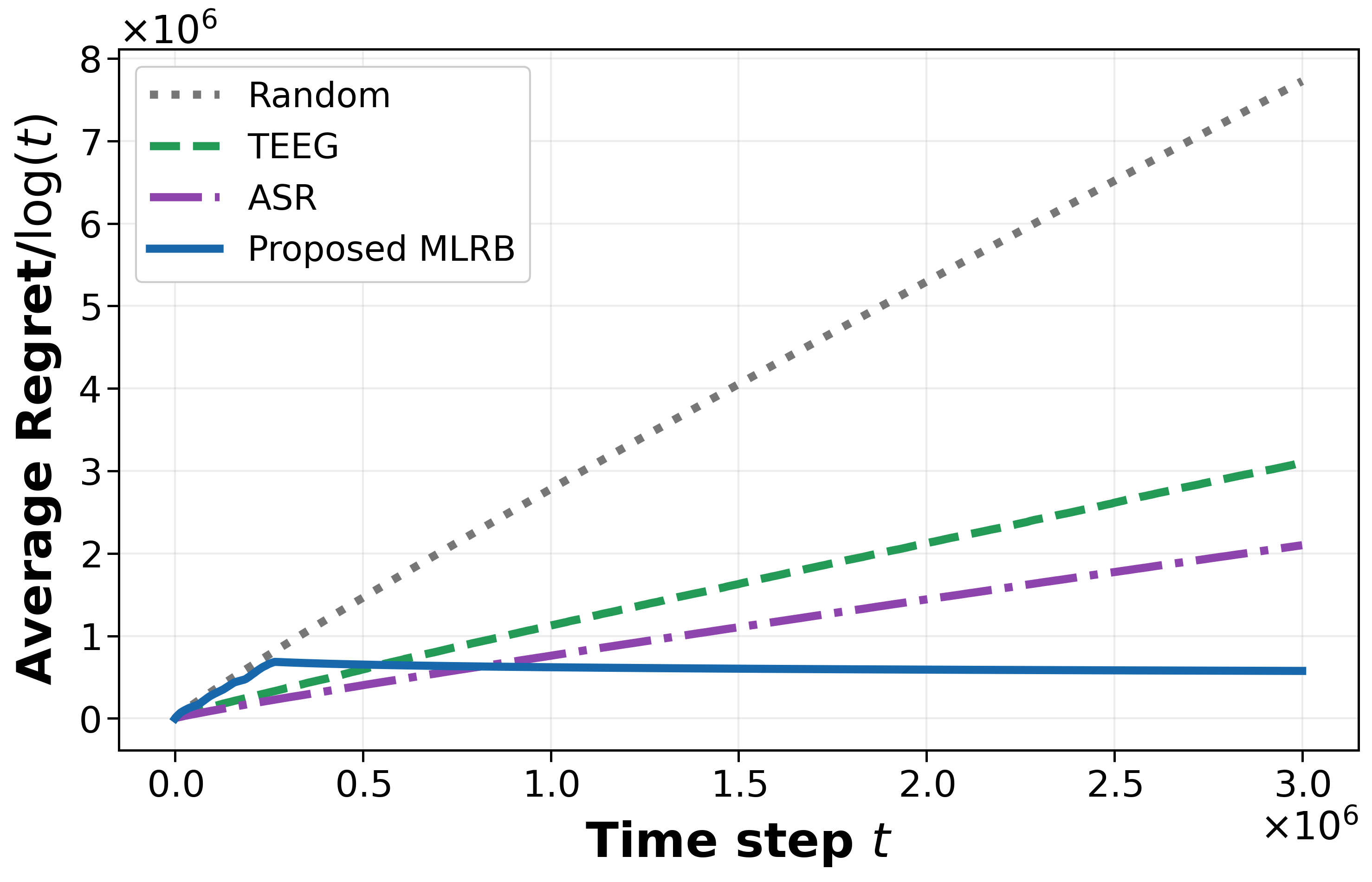}
    \caption{Normalized cumulative regret $R(t)/\log(t)$ of MLRB, ASR,
    TEEG, and Random with respect to the myopic genie. $K=10$, $S=5$,
    $T=3\times 10^{6}$.}
    \label{fig:regret_comparison}
\end{figure}

Fig.~\ref{fig:regret_comparison} plots the normalized regret of all four
algorithms. During its initial exploration phase, MLRB probes each
channel consecutively to estimate its transition dynamics, regardless of
the channel quality, so its regret grows approximately linearly and is
initially higher than that of ASR and TEEG. This phase lasts about
$\tbd{2.7\times 10^{5}}$ slots, approximately $\tbd{9}\%$ of the horizon.
Once exploration ends, MLRB follows the learned myopic policy, its regret
essentially stops growing, and $R(t)/\log(t)$ levels off and slowly
decreases, confirming the logarithmic regret bound of
Theorem~\ref{theorem:logarithmic-bound}. In contrast, the normalized
regret of the competing algorithms grows without bound. ASR and TEEG
converge to a fixed channel, which incurs a positive expected loss
relative to the myopic genie whenever another channel is myopically
better, so their regret grows linearly in time. As a result, MLRB attains
lower regret than TEEG after $t\approx\tbd{5.5\times 10^{5}}$ and than
ASR after $t\approx\tbd{8\times 10^{5}}$, and at $t = T$ the normalized
regret of ASR, TEEG, and Random is approximately $\tbd{3.6}$,
$\tbd{5.3}$, and $\tbd{13}$ times that of MLRB, respectively.

\subsection{Experiment 2: Channel Stickiness}

Next, we study the effect of the channel mixing speed. Starting from the
transition matrices $\mathbf{P}^{(k)}$ of Experiment~1, we construct
\begin{equation}
    \mathbf{P}^{(k)}_{\alpha}
    = \alpha\,\mathbf{P}^{(k)} + (1-\alpha)\,\mathbf{I},
    \qquad \alpha \in (0,1],
\end{equation}
which preserves the rewards and the stationary state distributions but
scales every state-exit probability by $\alpha$. Here, $\mathbf{I}$  denotes the identity matrix. Consequently, each
channel remains in its current state roughly $1/\alpha$ times longer, so
smaller values of $\alpha$ correspond to stickier, more slowly mixing
channels; $\alpha = 1$ recovers Experiment~1. Such slowly mixing dynamics
are characteristic of wireless environments with slow fading or low-mobility users. We consider $\alpha \in \{1, 0.5, 0.2, 0.1, 0.05\}$.

\begin{figure}[!t]
    \centering
    \includegraphics[width=\columnwidth]{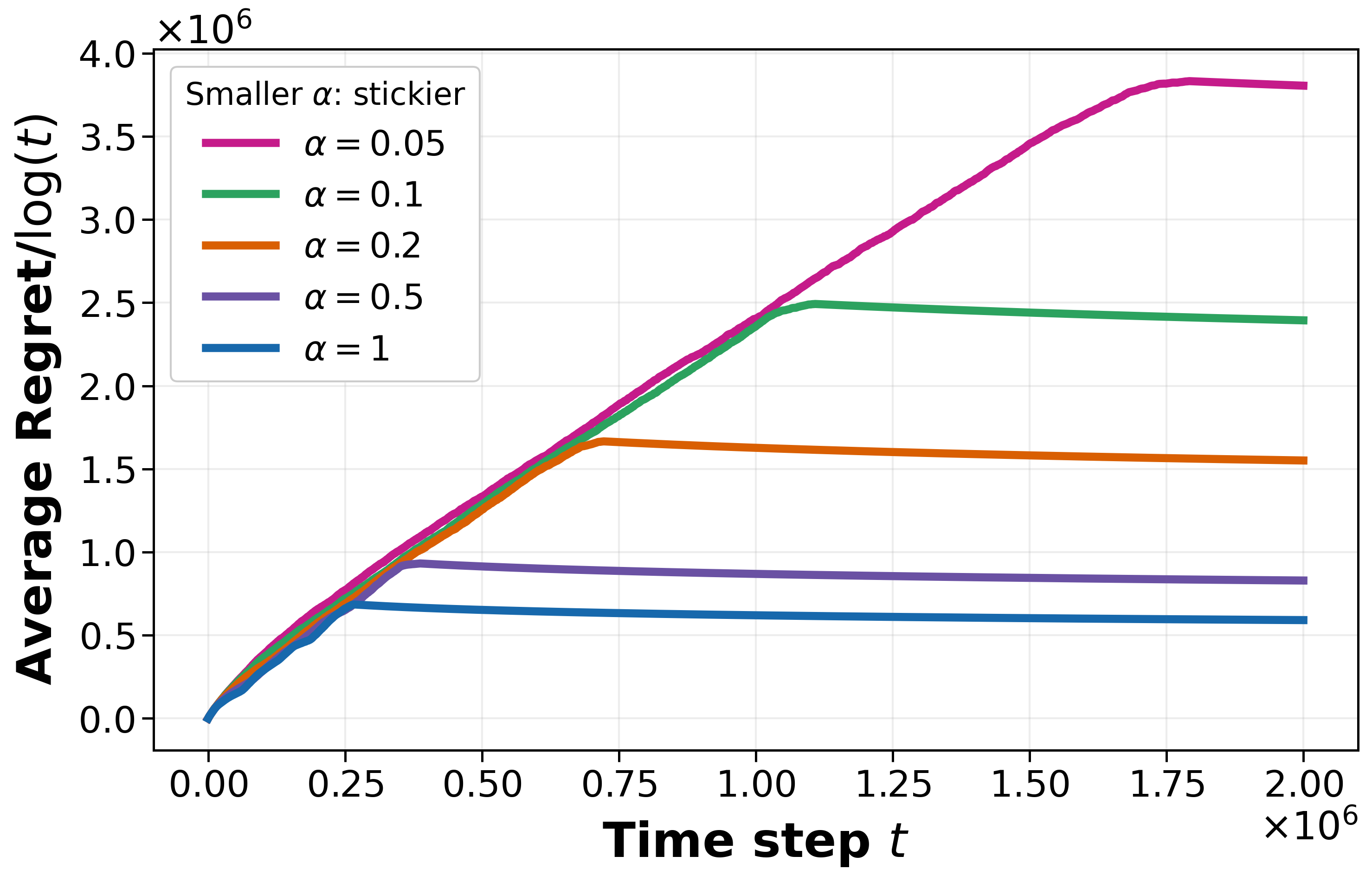}
    \caption{Normalized cumulative regret $R(t)/\log(t)$ of MLRB for
    different values of the mixing parameter $\alpha$ (smaller $\alpha$:
    stickier channels). $K=10$, $S=5$, $T=2\times 10^{6}$.}
    \label{fig:stickiness}
\end{figure}

Fig.~\ref{fig:stickiness} shows that stickier channels require longer
exploration: because consecutive samples of a sticky channel tend to
remain in the same state, collecting $c\log(t)$ transitions out of every
state takes longer. The exploration phase grows from about
$\tbd{2.7\times 10^{5}}$ slots for $\alpha=1$ to about
$\tbd{1.8\times 10^{6}}$ slots for $\alpha=0.05$, and the level at which
the normalized regret stabilizes increases accordingly. This is
consistent with Lemma~\ref{lemma:exploration-rounds-bound}, where the
exploration cost scales with the expected hitting time $T_{\max}$, which
grows as the chains mix more slowly. Nevertheless, for every value of
$\alpha$, $R(t)/\log(t)$ levels off once exploration ends: slower mixing
increases the regret constant without affecting the logarithmic order,
in agreement with Theorem~\ref{theorem:logarithmic-bound}.

\subsection{Experiment 3: Problem Size}

\begin{figure}[!t]
    \centering
    \includegraphics[width=\columnwidth]{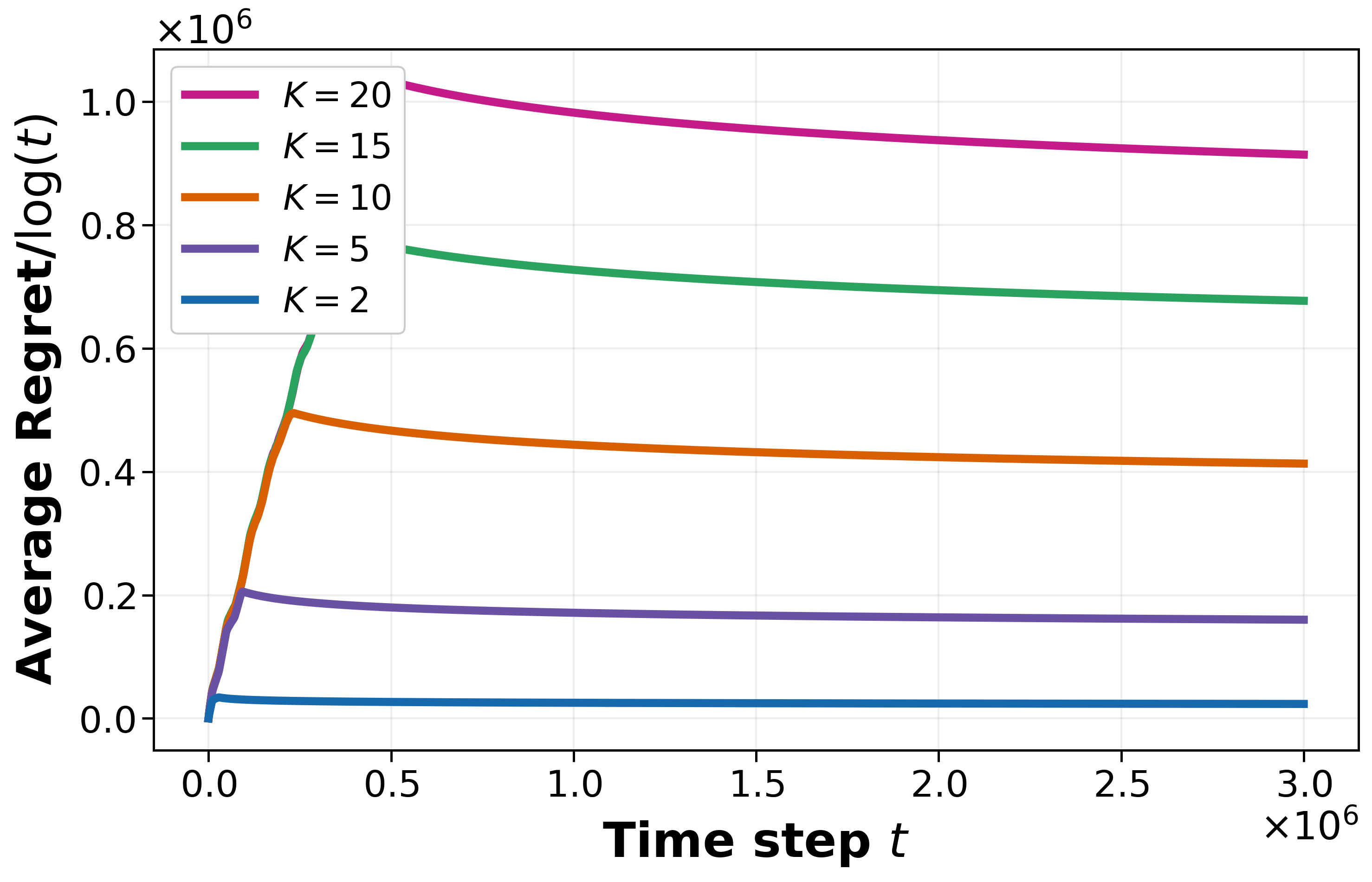}
    \caption{Normalized cumulative regret $R(t)/\log(t)$ of MLRB for
    different numbers of channels $K$. $S=5$, $T=3\times 10^{6}$.}
    \label{fig:scaling_K}
\end{figure}

\begin{figure}[!t]
    \centering
    \includegraphics[width=\columnwidth]{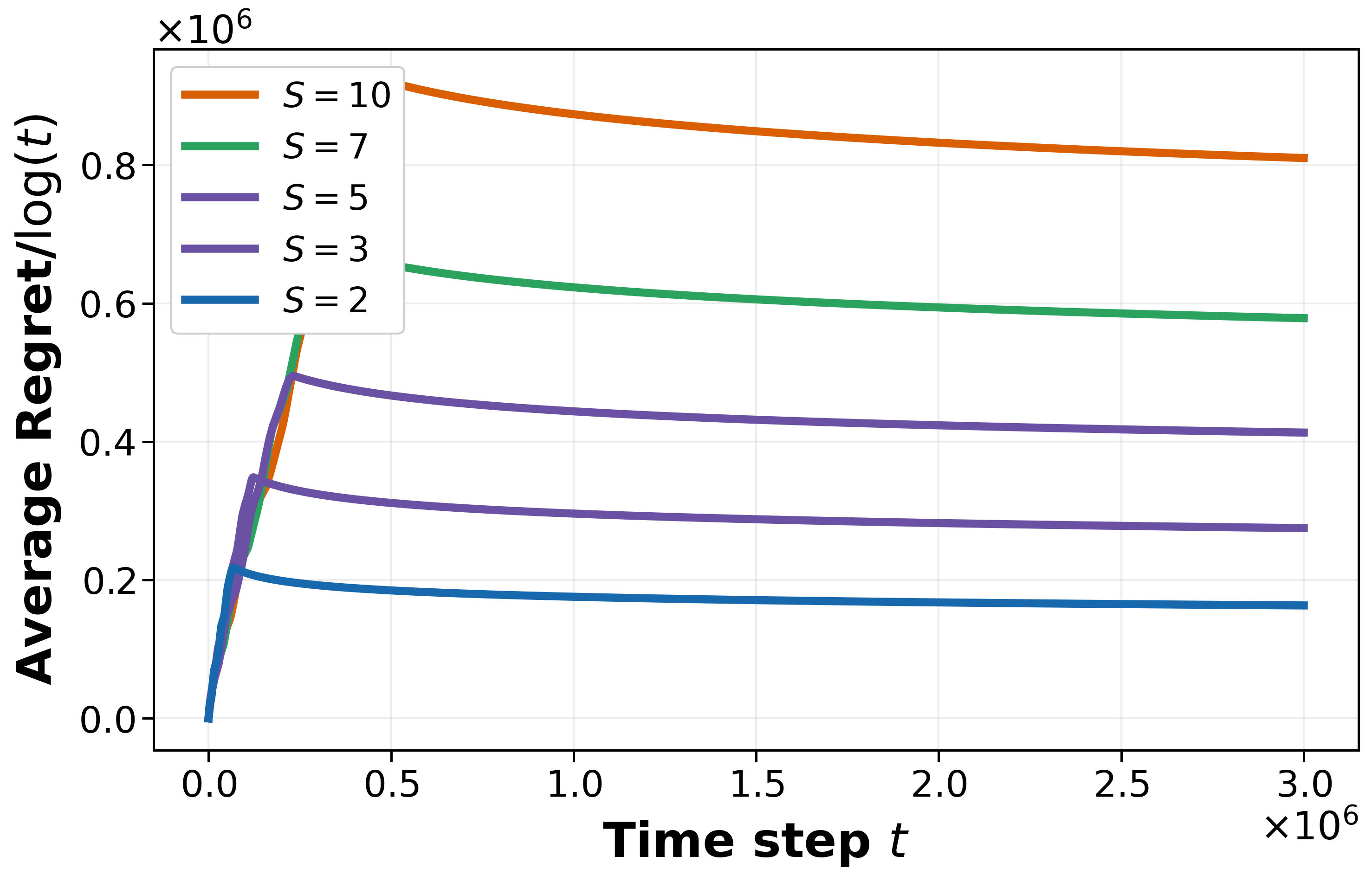}
    \caption{Normalized cumulative regret $R(t)/\log(t)$ of MLRB for
    different numbers of states $S$. $K=10$, $T=3\times 10^{6}$.}
    \label{fig:scaling_S}
\end{figure}

To assess the scalability of MLRB, we vary the number of channels
$K \in \{2, 5, 10, 15, 20\}$ with $S = 5$ states, and the number of
states $S \in \{2, 3, 5, 7, 10\}$ with $K = 10$ channels, using
transition matrices different from those of Experiments~1 and~2.
Figs.~\ref{fig:scaling_K} and~\ref{fig:scaling_S} show that the normalized regret stabilizes in
every tested configuration, confirming that MLRB converges for both a
larger number of channels and a finer channel quality granularity.
Larger problems require estimating a larger transition model before
reliable channel selection is possible: the exploration phase grows from
about $\tbd{2\times 10^{4}}$ slots for $K=2$ to about
$\tbd{5\times 10^{5}}$ slots for $K=20$, and from about
$\tbd{1\times 10^{5}}$ slots for $S=2$ to about $\tbd{5\times 10^{5}}$
slots for $S=10$, with a corresponding increase in the stabilized level
of the normalized regret. This growth is roughly proportional to the
number of channels and states, reflecting the exploration cost of
Lemma~\ref{lemma:exploration-rounds-bound}, which is proportional to the
number of states of each channel and accumulates over channels. Since
this cost grows only logarithmically in $T$, its share of the horizon
vanishes as $T$ grows.

\subsection{Experiment 4: Transmission Rate}

\begin{figure}[!t]
    \centering
    \includegraphics[width=\columnwidth]{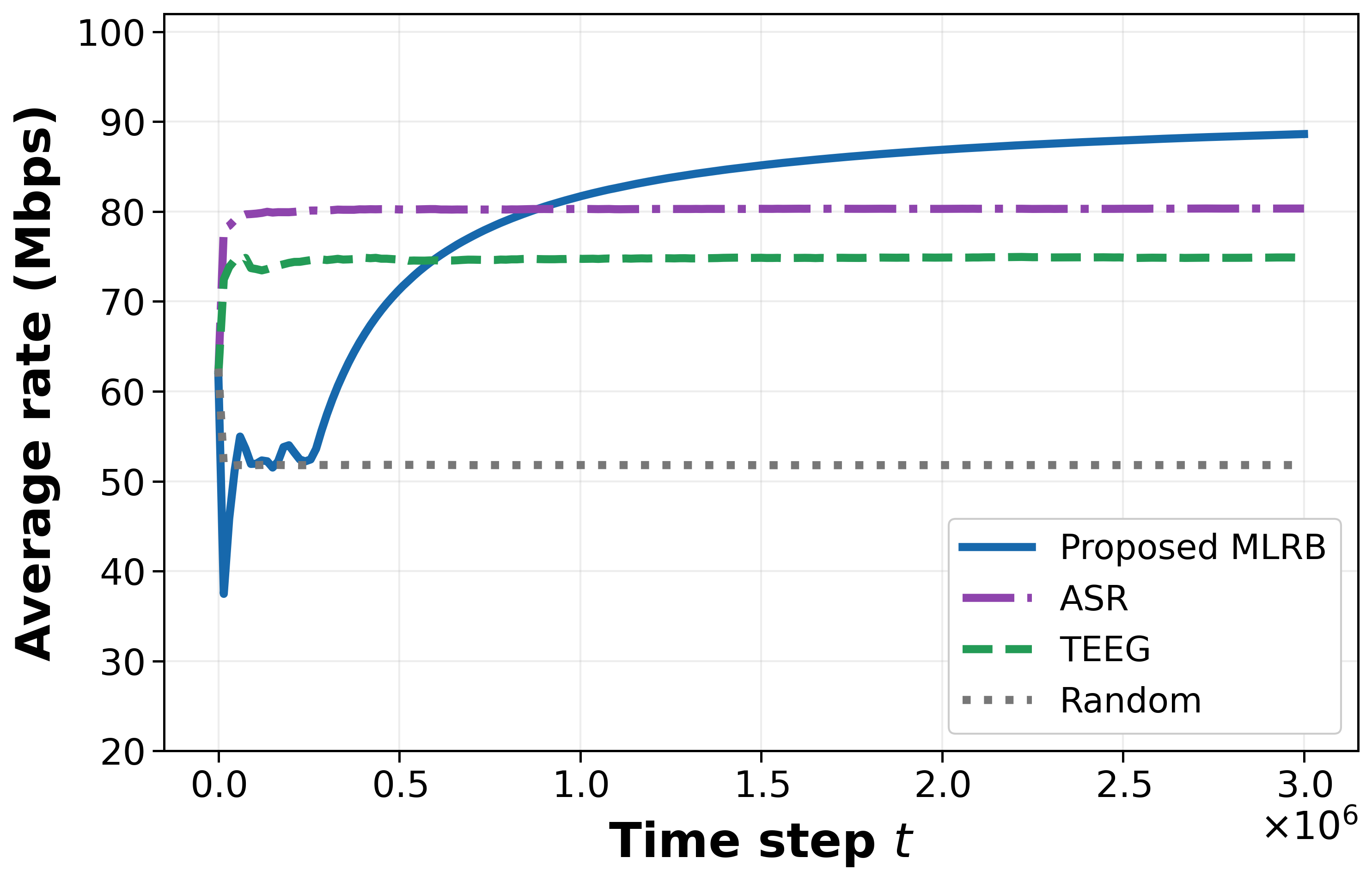}
    \caption{Running average transmission rate (Mbps) of MLRB, ASR,
    TEEG, and Random. $K=10$, $S=5$, $T=3\times 10^{6}$.}
    \label{fig:rate}
\end{figure}

Finally, we compare the throughput achieved by the algorithms in the
setting of Experiment~1. Fig.~\ref{fig:rate} shows the running average
transmission rate
$\frac{1}{t}\sum_{\tau=1}^{t} r^{(A_\tau)}\big(X_{\tau+1}^{(A_\tau)}\big)$
of each algorithm as a function of time. ASR and TEEG converge quickly to approximately $\tbd{80}$\,Mbps and $\tbd{75}$\,Mbps respectively, and
remain there: both algorithms concentrate on the channel with the highest
stationary mean rate, so their long-run throughput is capped by that
channel's average. MLRB behaves differently. During its initial
exploration phase, it probes channels consecutively regardless of their
quality, and its average rate is close to that of the Random baseline
($\approx\tbd{52}$\,Mbps). Once exploration ends, MLRB follows the learned
myopic policy, switching channels according to their current belief
states, and its running average increases steadily: it overtakes TEEG
at $t\approx\tbd{5.8\times 10^{5}}$ and ASR at
$t\approx\tbd{8.8\times 10^{5}}$, and reaches approximately
$\tbd{88.5}$\,Mbps at $t = T$, the highest long-term average rate among
all algorithms.

The gap between MLRB and ASR illustrates the difference between the two
benchmarks. Algorithms designed for weak regret, such as ASR, learn
faster but converge to a fixed channel, and are therefore limited to the
best stationary mean rate. MLRB pays a larger up-front learning cost to
estimate the transition dynamics, but then tracks the time-varying
channel qualities and exceeds the best stationary rate.

\section{Conclusion}
\label{sec:conclusion}

We introduced the MLRB algorithm for learning the myopic policy in
restless multi-armed bandits with unknown Markovian dynamics.
By jointly estimating channel transition probabilities, maintaining
belief states under partial observability, and applying the myopic
decision rule, MLRB achieves logarithmic cumulative regret with
respect to a myopic genie benchmark, a dynamic performance criterion that goes beyond the weak regret benchmarks used in prior work. Extensive
simulations in a cognitive radio setting validated the theoretical
guarantees, demonstrating that the normalized regret $R(t)/\log(t)$
stabilizes across benchmark, slowly mixing, and large-scale scenarios.
A direct comparison with state-of-the-art algorithms showed that
MLRB achieves the highest average transmission rate,
confirming the advantage of belief-state tracking and accurate
transition estimation in dynamic spectrum access systems.
    \appendices
    \section{Proofs}
    \input{appendix_TG}

    \bibliographystyle{IEEEtran}
    \bibliography{Ba_Ga_Co_Myopic_bib}

    \end{document}

%% file: appendix_TG.tex
\begingroup
\color{black}




\subsection[Proof of Lemma~\ref{lemma:regret-decomposition}]{Proof of Lemma~\ref{lemma:regret-decomposition}}\label{app:regret-decomposition-proof}

\begin{proof}
Define the sum of expected myopic rewards evaluated along the learner's
history by
\[
S_T:=\mathbb E_{\mathrm{MLRB},b_1}\!\left[
\sum_{t=1}^T\max_{k\in\calK}\mu_{t+1}^{(k)}\right].
\]
Adding and subtracting $S_T$ in Eq.~\eqref{eq:regret} gives
\begin{align}
R_{\mathrm{MLRB}}(T)
&=\big[J_{\mathrm{myopic}}(T;b_1)-S_T\big]\notag\\
&\quad+\big[S_T-J_{\mathrm{MLRB}}(T;b_1)\big].
\label{eq:regret-history-split}
\end{align}
The first term accounts for the different observation histories. The
second is the cumulative immediate loss along the learner's history.

\textbf{Bounding the second term in Eq.~(\ref{eq:regret-history-split})}:
Conditional on the learner's history and selected arm, its
expected reward is $\mu_{t+1}^{(A_t)}$. By the law of total expectation,
\[
J_{\mathrm{MLRB}}(T;b_1)
=\mathbb E_{\mathrm{MLRB},b_1}\!\left[
\sum_{t=1}^T\mu_{t+1}^{(A_t)}\right].
\]
Subtracting this expression from $S_T$ and using the definition of
$\Delta_t^{(A_t)}$ gives
\begin{align}
R_{\mathrm{loc}}(T)&:=S_T-J_{\mathrm{MLRB}}(T;b_1)\notag\\
&=\mathbb E_{\mathrm{MLRB},b_1}\!\left[
\sum_{t=1}^T\Delta_t^{(A_t)}\right].
\label{eq:gap-decomposition}
\end{align}\vspace{0.3cm}

\noindent
\textbf{Bounding the first term in Eq.~(\ref{eq:regret-history-split})}:
Let $b_t=(\boldsymbol\beta_t^{(k)})_{k=1}^K$ denote the learner's true
joint belief. For $b=(\boldsymbol\beta^{(k)})_{k=1}^K$, write
$r_m(b):=\max_{k\in\calK}\boldsymbol\beta^{(k)\top}\mathbf P^{(k)}\mathbf r^{(k)}$,
so that $r_m(b_t)=\max_k\mu_{t+1}^{(k)}$.
Let $Q_a(b,\cdot)$ denote the true next-belief distribution after
selecting arm $a$, and let $Q_m(b,\cdot)$ denote this distribution
under the myopic rule in Eq.~\eqref{eq:myopic_action}. For bounded $f$, write
\[
Q_a f(b):=\int f(b')Q_a(b,db'),
\]
and use the same convention for $Q_m f(b)$. Thus, $Q_a f(b)$ is the
expected value of $f$ after the next belief update.

Set $J_{\mathrm{myopic}}(0;b)=0$. Separating the first reward from the
remaining $n$ rewards gives, for every $n\ge0$,
\begin{align}
&J_{\mathrm{myopic}}(n+1;b)\notag\\
&\quad=r_m(b)+\big(Q_m J_{\mathrm{myopic}}(n;\cdot)\big)(b).
\label{eq:myopic-finite-horizon-recursion}
\end{align}
We apply this recursion along the learner's history to compare
$J_{\mathrm{myopic}}(T;b_1)$ with $S_T$. Let
$M_T:=\sum_{t=1}^T\mathbf1\{A_t\ne k_t^\star\}$ count the departures
from the myopic choice.\vspace{0.2cm}

\begin{lemma}\label{lemma:myopic-history-comparison}
Under the condition in Eq.~\eqref{eq:myopic-reward-span}, for every
$T\ge1$,
\begin{equation}
\left|J_{\mathrm{myopic}}(T;b_1)-S_T\right|
\le H_m\mathbb E_{\mathrm{MLRB},b_1}[M_T].
\label{eq:myopic-history-bound}
\end{equation}
\end{lemma}
\begin{proof}
Fix $T$. Applying Eq.~\eqref{eq:myopic-finite-horizon-recursion} with
$n=T-t$ at $b_t$ and adding and subtracting the expected remaining
reward after action $A_t$ gives
\begin{align*}
&J_{\mathrm{myopic}}(T-t+1;b_t)\\
&\quad=r_m(b_t)+\big(Q_{A_t}J_{\mathrm{myopic}}(T-t;\cdot)\big)(b_t)\\
&\qquad+\big[(Q_m-Q_{A_t})J_{\mathrm{myopic}}(T-t;\cdot)\big](b_t).
\end{align*}
Conditional on the learner's history and action, the $Q_{A_t}$ term
is the expected value of $J_{\mathrm{myopic}}(T-t;b_{t+1})$.
Taking expectations and summing over $t=1,\ldots,T$ therefore
cancels the intermediate remaining-reward terms. Since
$J_{\mathrm{myopic}}(0;b_{T+1})=0$, we obtain
\begin{align}
&J_{\mathrm{myopic}}(T;b_1)-S_T\notag\\
&\quad=\mathbb E_{\mathrm{MLRB},b_1}\sum_{t=1}^T
\big[(Q_m-Q_{A_t})J_{\mathrm{myopic}}(T-t;\cdot)\big](b_t).
\label{eq:separate-history-comparison}
\end{align}
When $A_t=k_t^\star$, the two next-belief distributions coincide,
so the corresponding summand is zero. Otherwise, both distributions
are supported on $\mathcal B_0$, and
Eq.~\eqref{eq:myopic-reward-span} implies that their expectations of
$J_{\mathrm{myopic}}(T-t;\cdot)$ differ by at most $H_m$. This also
holds at $t=T$, when that function is identically zero. Consequently,
\[
\left|\big[(Q_m-Q_{A_t})J_{\mathrm{myopic}}(T-t;\cdot)\big](b_t)\right|
\le H_m\mathbf1\{A_t\ne k_t^\star\}.
\]
Applying this bound in Eq.~\eqref{eq:separate-history-comparison}
and taking the absolute value proves the lemma.
\end{proof}

Combining Lemma~\ref{lemma:myopic-history-comparison} with
Eq.~\eqref{eq:regret-history-split} and the nonnegativity of
$R_{\mathrm{loc}}(T)$ gives
\begin{equation}\label{eq:absolute-regret-decomposition}
|R_{\mathrm{MLRB}}(T)|\le R_{\mathrm{loc}}(T)+H_m\mathbb E[M_T].
\end{equation}
Since $\Delta_t^{(A_t)}=0$ whenever $A_t=k_t^\star$, substituting the
definitions of $R_{\mathrm{loc}}(T)$ and $M_T$ proves the stated
bound in Eq.~\eqref{eq:regret-decomposition}.

\end{proof}

\subsection[Proof of Lemma~\ref{lemma:exploration-rounds-bound}]{Proof of Lemma~\ref{lemma:exploration-rounds-bound}} \label{app:exploration-rounds-proof}

\begin{proof}
Fix arm $k$.
Partition its exploration rounds into exploration \emph{episodes}:
at the start of an episode, choose any row $i$ with
$C_t^{(k)}(i)\le\lfloor c\log t\rfloor$, and continue until this count increases or the
horizon ends. This partition is used only in the analysis.

While the target count is unchanged, it remains at or below the evolving
threshold, so the exploration continues on arm $k$.
Every completed episode increases its target count by one. Thus
successive episodes targeting the same row have strictly increasing
starting counts, each in $\{0,\ldots,\lfloor c\log T\rfloor\}$. There are at most
$\lfloor c\log T\rfloor+1$ episodes per row, including a possible final unfinished
one, and at most $S^{(k)}(\lfloor c\log T\rfloor+1)$ episodes in total.

Conditional on the history at an episode's start, one pull suffices
to obtain an observation of arm $k$. From that state, the expected
time to hit the target row is at most
$\max_{i',j'}\mathbb E[T_{i'j'}^{(k)}]$, and one further pull observes
the next state. Hence an episode has conditional expected
length at most
\[
2+\max_{i',j'}\mathbb E[T_{i'j'}^{(k)}]\le T_{\max}+1.
\]
Truncation at the horizon can only shorten this length.
Summing these conditional bounds over the deterministically bounded
number of episodes gives
\begin{align}
\mathbb{E}\!\left[N_{T,O}^{(k)}\right]
&\le S^{(k)}(\lfloor c\log T\rfloor+1)(T_{\max}+1)\notag\\
&\le (S^{(k)}+1)(\lfloor c\log T\rfloor+1)(T_{\max}+1).
\label{eq:exploration-count-bound}
\end{align}
\end{proof}

\subsection[Proof of Lemma~\ref{lemma:belief-estimation}]{Proof of Lemma~\ref{lemma:belief-estimation}}
\label{app:belief-estimation-proof}

\begin{proof}
Fix arm $k$ and an exploitation round $t$. Before exploitation is
possible, every row count is positive, so every arm has already been
observed. The estimate of arm $k$ changes only when an exploration
transition of that arm is observed. This observation also resets its
true and estimated beliefs to the same point mass. Between its last observation
and round $t$, the estimate is therefore constant, even if other arms
are explored. On this interval write
$\widehat{\mathbf P}^{(k)}:=\widehat{\mathbf P}_t^{(k)}$.

The Doeblin condition in Eq.~\eqref{eq:doeblin} implies that, for any
two distributions $u,v\in\Delta(\calS^{(k)})$,\vspace{0.2cm}
\begin{equation}
\label{eq:dobrushin_contraction}
\big\|\mathbf P^{(k)\top}u - \mathbf P^{(k)\top}v\big\|_1
\ \le\ (1-\rho_k)\,\|u-v\|_1.\vspace{0.2cm}
\end{equation}
Indeed, $\sum_s(u_s-v_s)=0$, and
$P^{(k)}(s,j)-\rho_k\nu^{(k)}(j)\ge0$ by Eq.~\eqref{eq:doeblin}.
Therefore,\vspace{0.2cm}
\begin{align*}
&\big\|\mathbf P^{(k)\top}(u-v)\big\|_1\\
&=\sum_j\left|\sum_s
\big(P^{(k)}(s,j)-\rho_k\nu^{(k)}(j)\big)(u_s-v_s)\right|\\
&\le\sum_s|u_s-v_s|\sum_j
\big(P^{(k)}(s,j)-\rho_k\nu^{(k)}(j)\big)\\
&=(1-\rho_k)\|u-v\|_1,
\end{align*}\vspace{0.2cm}
where the last equality uses that each row of $\mathbf P^{(k)}$ and
$\nu^{(k)}$ sum to one.

For any distribution $u\in\Delta(\calS^{(k)})$,
\begin{align}
\|(\widehat{\mathbf P}^{(k)\top}-\mathbf P^{(k)\top})u\|_1
&=\|u^\top(\widehat{\mathbf P}^{(k)}-\mathbf P^{(k)})\|_1
\notag\\
&\le \|\widehat{\mathbf P}^{(k)}-\mathbf P^{(k)}\|_{\infty,1}.
\label{eq:row_norm_bound}
\end{align}

Between observations of arm $k$, the true and estimated beliefs evolve by prediction:
\[
\boldsymbol{\beta}_{t+1}^{(k)}=\mathbf P^{(k)\top}\boldsymbol{\beta}_t^{(k)},
\qquad
\widehat{\boldsymbol{\beta}}_{t+1}^{(k)}=\widehat{\mathbf P}^{(k)\top}\widehat{\boldsymbol{\beta}}_t^{(k)}.
\]
Note that when arm $k$ is observed, the belief collapses to a unit vector under both the true and estimated models.
Let $e_t := \|\boldsymbol{\beta}_t^{(k)}-\widehat{\boldsymbol{\beta}}_t^{(k)}\|_1$.
Then
\begin{align*}
e_{t+1}
&= \big\|\mathbf P^{(k)\top}\boldsymbol{\beta}_t^{(k)} - \widehat{\mathbf P}^{(k)\top}\widehat{\boldsymbol{\beta}}_t^{(k)}\big\|_1\\
&\le \big\|\mathbf P^{(k)\top}(\boldsymbol{\beta}_t^{(k)}-\widehat{\boldsymbol{\beta}}_t^{(k)})\big\|_1\\
&\quad + \big\|(\mathbf P^{(k)\top}-\widehat{\mathbf P}^{(k)\top})\widehat{\boldsymbol{\beta}}_t^{(k)}\big\|_1\\
&\le (1-\rho_k)\,e_t \;+\;\|\widehat{\mathbf P}^{(k)}-\mathbf P^{(k)}\|_{\infty,1},
\end{align*}
where we used \eqref{eq:dobrushin_contraction} and \eqref{eq:row_norm_bound}.

Let $\tau=\tau_k(t)\le t$ be the belief time immediately after the
last observation of arm $k$ before round $t$; that observation was made
in round $\tau-1$. Then $e_\tau=0$, irrespective of the initial
estimated belief. Unrolling the recursion from $\tau$ to $t$ yields
\begin{align}
e_t &\ \le\ \sum_{m=0}^{t-\tau-1}(1-\rho_k)^m\,\|\widehat{\mathbf P}^{(k)}-\mathbf P^{(k)}\|_{\infty,1}
\notag\\
&\ \le\ \frac{1}{\rho_k}\,\|\widehat{\mathbf P}^{(k)}-\mathbf P^{(k)}\|_{\infty,1}.
\label{eq:belief_vs_P}
\end{align}
\end{proof}

\subsection[Proof of Theorem~\ref{theorem:logarithmic-bound}]{Proof of Theorem~\ref{theorem:logarithmic-bound}} \label{app:theorem-proof}

We first establish a concentration bound for the transition estimates.

\begin{lemma}[Concentration of transition estimates]
\label{lemma:transition-concentration}
For every arm $k\in\calK$, states $i,j\in\calS^{(k)}$, time $t\ge1$,
integer $s\ge1$, and $\varepsilon>0$,
\begin{align}
&\mathbb P\!\left(
 C_t^{(k)}(i)=s,\,
 \left|\hat P_t^{(k)}(i,j)-P^{(k)}(i,j)\right|\ge\varepsilon
 \right)\notag\\
&\hspace{3em}\le 2e^{-2s\varepsilon^2}.
\label{eq:transition-hoeffding}
\end{align}
\end{lemma}
\begin{proof}
Fix $k,i,j$. Only transitions observed during exploration, with
$A_{u-1}=A_u=k$, are used to estimate $\mathbf P^{(k)}$; round $u-1$
may be either exploration or exploitation. Let $I_u$ indicate that
round $u$ supplies such a transition from state $i$. Then
\begin{align*}
C_t^{(k)}(i)&=\sum_{u<t}I_u,\\
N_t^{(k)}(i,j)&=\sum_{u<t}I_u\mathbb I\{X_{u+1}^{(k)}=j\}.
\end{align*}
Whether a transition is used in the estimate is determined before the
next state is observed. Let $\mathcal F_u$ contain the learner's history
just before the transition in round $u$, including the selected action.
Then $I_u$ is $\mathcal F_u$-measurable. On $\{I_u=1\}$, the current
state is known to be $i$, so the conditional probability that the next
state is $j$ equals $P^{(k)}(i,j)$. Hoeffding's lemma therefore gives,
for every $\lambda\in\mathbb R$,\vspace{0.2cm}
\[
\mathbb E\!\left[
 e^{\lambda I_u(\mathbb I\{X_{u+1}^{(k)}=j\}-P^{(k)}(i,j))
       -\lambda^2 I_u/8}\mid\mathcal F_u\right]\le1.\vspace{0.2cm}
\]
Consequently,
\begin{align*}
M_t(\lambda):=\exp\Big(&\lambda\big[
 N_t^{(k)}(i,j)-P^{(k)}(i,j)C_t^{(k)}(i)\big]\\
&-\frac{\lambda^2}{8}C_t^{(k)}(i)\Big)
\end{align*}
is a nonnegative supermartingale with $M_1(\lambda)=1$, hence
$\mathbb E[M_t(\lambda)]\le1$.
For $\lambda>0$, on the event
$C_t^{(k)}(i)=s$ and $\hat P_t^{(k)}(i,j)-P^{(k)}(i,j)\ge\varepsilon$,
we have $M_t(\lambda)\ge e^{\lambda s\varepsilon-\lambda^2s/8}$.
Markov's inequality yields\vspace{0.2cm}
\begin{align*}
&\mathbb P\!\left(C_t^{(k)}(i)=s,\,
 \hat P_t^{(k)}(i,j)-P^{(k)}(i,j)\ge\varepsilon\right)\\
&\hspace{3em}\le e^{-\lambda s\varepsilon+\lambda^2s/8}.
\end{align*}\vspace{0.2cm}
Taking $\lambda=4\varepsilon$ gives $e^{-2s\varepsilon^2}$.
The lower tail follows by taking $\lambda=-4\varepsilon$; adding the
two bounds proves Eq.~\eqref{eq:transition-hoeffding}.
\end{proof}

\begin{proof}[Proof of Theorem~\ref{theorem:logarithmic-bound}]
Recall that
$\Delta_t^{(k)}=\max_j\mu_{t+1}^{(j)}-\mu_{t+1}^{(k)}$.
Let $\bar\Delta^{(k)}$ be its essential supremum over time.
By the gap decomposition in Eq.~\eqref{eq:gap-decomposition},
\begin{equation}\label{eq:local-regret-decomposition}
R_{\mathrm{loc}}(T)\;\le\;\sum_{k=1}^K \bar{\Delta}^{(k)}\,\mathbb{E}\!\left[N_T^{(k)}\right],
\end{equation}
where
\[
N_T^{(k)}:=\sum_{t=1}^T\mathbf1\{A_t=k,\,\Delta_t^{(k)}>0\}
\]
counts only positive-gap selections of arm $k$. Selections of any
true myopic maximizer incur zero local regret, including ties.
Bounding the local regret is thus reduced to bounding $\mathbb E[N_T^{(k)}]$ for all $k \in \mathcal{K}$.

We can further divide the horizon into exploration and exploitation rounds. Denote by $E_t$ the event that MLRB exploits at time $t$.
Let $N_{T,O}^{(k)}:=\sum_{t=1}^T\mathbf1\{A_t=k,E_t^c\}$ count
all exploration rounds devoted to arm $k$, as in
Lemma~\ref{lemma:exploration-rounds-bound}, and let
\begin{equation}\label{eq:num-exploitation}
N_{T,I}^{(k)}:=\sum_{t=1}^T
\mathbf1\{A_t=k,\,\Delta_t^{(k)}>0,\,E_t\}.
\end{equation}
Then $N_T^{(k)}\le N_{T,O}^{(k)}+N_{T,I}^{(k)}$. Lemma~\ref{lemma:exploration-rounds-bound} gives\vspace{0.2cm}
\begin{align}\label{eq:suboptimal-exploration-bound}
\mathbb E[N_{T,O}^{(k)}]
&\le (S^{(k)}+1)(\lfloor c\log T\rfloor+1)\notag\\
&\qquad\times(T_{\max}+1).
\end{align}
For clarity, we divide the remainder of the proof into five steps.\vspace{0.2cm}

\noindent
\textbf{Step 1: Bounding $\mathbb E[N_{T,I}^{(k)}]$.} By Eq.~\eqref{eq:num-exploitation},
\[
\mathbb E[N_{T,I}^{(k)}]
=\sum_{t=1}^T\mathbb P(A_t=k,\,\Delta_t^{(k)}>0,\,E_t).
\]
Under the exploitation rule in Eq.~\eqref{eq:estimated-tie-rule},
a positive-gap selection requires at least one reward estimation error
to be at least $\Delta_{\min}/4$, as verified in the tie-breaking
argument below. Hence,
\begin{align}
\mathbb E[N_{T,I}^{(k)}]
\le\sum_{t=1}^T\mathbb P\!\Bigl(E_t,\max_{j\in\calK}
\big|\hat\mu_{t+1}^{(j)}-\mu_{t+1}^{(j)}\big|
\ge\frac{\Delta_{\min}}4\Bigr).
\label{eq:exploitation-via-reward-error}
\end{align}
To bound these probabilities, we express the reward estimation error
in terms of the belief and transition estimation errors:\vspace{0.2cm}
\begin{align}
\big|\hat\mu_{t+1}^{(k)}-\mu_{t+1}^{(k)}\big|
&=
\Big|
   \hat{\boldsymbol{\beta}}_t^{(k)\top}
   \hat{\mathbf P}_t^{(k)} \mathbf r^{(k)}
 - \boldsymbol{\beta}_t^{(k)\top}
   \mathbf P^{(k)} \mathbf r^{(k)}
\Big|
\notag\\
&\le
\|\mathbf r^{(k)}\|_\infty
\Bigg(
\max_{i\in\mathcal S^{(k)}}
   \big\|
   \hat{\mathbf P}_t^{(k)}(i,\cdot)
   -\mathbf P^{(k)}(i,\cdot)
   \big\|_1
\notag\\
&\qquad\qquad\qquad
   +\big\|
   \hat{\boldsymbol{\beta}}_t^{(k)}
   -\boldsymbol{\beta}_t^{(k)}
   \big\|_1
\Bigg).
\label{eq:mu_lipschitz_aligned}
\end{align}\vspace{0.2cm}
During exploitation, Lemma~\ref{lemma:belief-estimation} therefore gives
\begin{align}
&\big|\hat\mu_{t+1}^{(k)}-\mu_{t+1}^{(k)}\big|\notag\\
&\quad\le\|\mathbf r^{(k)}\|_\infty(1+\rho_k^{-1})
\|\hat{\mathbf P}_t^{(k)}-\mathbf P^{(k)}\|_{\infty,1}.
\label{eq:reward-transition-error}
\end{align}
It thus suffices to control the transition estimation errors for all
arms. Let $n_k(t):=\min_{i\in\mathcal S^{(k)}}C_t^{(k)}(i)$ be the
minimal row sample count for arm $k$ before round $t$, and define the
reward confidence radius
\begin{equation}
C_{t,n_k(t)}\triangleq\sqrt{\frac{L\log t}{n_k(t)}}
\label{eq:Ctn_def}
\end{equation}
for $n_k(t)>0$, with $L$ as defined in the main text.

\textbf{Step 2: Bounding the transition estimation error.}
For $t\ge2$, let $G_t$ be the event that, for every $k,i,j$ whose row
count is positive,
\begin{equation}\label{eq:simultaneous-transition-event}
\left|\hat P_t^{(k)}(i,j)-P^{(k)}(i,j)\right|
\le\sqrt{\frac{3\log t}{2C_t^{(k)}(i)}}.
\end{equation}
Since $C_t^{(k)}(i)\le t$, Lemma~\ref{lemma:transition-concentration}
and a union bound over the at most $K S_{\max}^2$ entries and possible
row counts give\vspace{0.2cm}
\begin{align}
\mathbb P(G_t^c)
&\le\sum_{k=1}^K\sum_{i,j\in\mathcal S^{(k)}}\sum_{s=1}^t
 2\exp\!\left(-2s\frac{3\log t}{2s}\right)\notag\\
&\le 2K S_{\max}^2\,t^{-2}.
\label{eq:simultaneous-transition-bound}
\end{align}\vspace{0.2cm}
On $G_t\cap E_t$, Eq.~\eqref{eq:simultaneous-transition-event} implies
\[
\|\hat{\mathbf P}_t^{(k)}-\mathbf P^{(k)}\|_{\infty,1}
\le S^{(k)}\sqrt{\frac{3\log t}{2n_k(t)}}.
\]
Substituting into Eq.~\eqref{eq:reward-transition-error} yields,
simultaneously for every arm,
\begin{align}
\left|\hat\mu_{t+1}^{(k)}-\mu_{t+1}^{(k)}\right|
&\le R_{\max}(1+\rho_k^{-1})S^{(k)}
 \sqrt{\frac{3\log t}{2n_k(t)}}\notag\\
&\le \sqrt{\frac{L\log t}{n_k(t)}}
 =C_{t,n_k(t)},
\label{eq:simultaneous-reward-bound}
\end{align}
where the second inequality uses $1+\rho_k^{-1}\le2/\rho_k$ and
$L=6(R_{\max}S_{\max})^2/\rho_{\min}^2$.\vspace{0.2cm}

\noindent
\textbf{Step 3: Tie-breaking during exploitation.}
We now justify the implication used in
Eq.~\eqref{eq:exploitation-via-reward-error} and show agreement with
the fixed choice among tied maximizers. Define
\begin{align}\label{eq:myopic-maximizing-set}
\mathcal O_t&:=\arg\max_{k\in\calK}\mu_{t+1}^{(k)},\notag\\
k_t^\star&:=\min\mathcal O_t.
\end{align}
Breaking exact ties between estimated rewards by the smallest index
does not suffice: estimation errors may order two arms with equal true
reward. For the version adopted in Theorem~\ref{theorem:logarithmic-bound}, MLRB replaces the exploitation selection by
\begin{align}
\widetilde{\mathcal O}_t
&:=\left\{k\in\calK:
\max_{j\in\calK}\hat\mu_{t+1}^{(j)}-\hat\mu_{t+1}^{(k)}
\le\frac{\Delta_{\min}}{2}\right\},\notag\\
A_t&:=\min\widetilde{\mathcal O}_t.
\label{eq:estimated-tie-rule}
\end{align}
This version uses $c=16L/\Delta_{\min}^2$, as in
Eq.~\eqref{eq:exploration-coefficient}; all other steps are as in
Algorithm~\ref{alg:mlrb}. On $G_t\cap E_t$,
Eq.~\eqref{eq:simultaneous-reward-bound} and $n_k(t)>c\log t$ give
\begin{equation}\label{eq:tie-reward-error}
\epsilon_t:=\max_{k\in\calK}
\left|\hat\mu_{t+1}^{(k)}-\mu_{t+1}^{(k)}\right|
<\frac{\Delta_{\min}}{4}.
\end{equation}
For every $k\in\mathcal O_t$,
\[
\max_{j\in\calK}\hat\mu_{t+1}^{(j)}-\hat\mu_{t+1}^{(k)}
\le2\epsilon_t<\frac{\Delta_{\min}}{2},
\]
whereas for every $k\notin\mathcal O_t$, the positive-gap assumption
gives
\[
\max_{j\in\calK}\hat\mu_{t+1}^{(j)}-\hat\mu_{t+1}^{(k)}
\ge\Delta_{\min}-2\epsilon_t>\frac{\Delta_{\min}}{2}.
\]
Thus $\widetilde{\mathcal O}_t=\mathcal O_t$ and $A_t=k_t^\star$ on
$G_t\cap E_t$.\vspace{0.2cm} 

\noindent
\textbf{Step 4: Completing the exploitation bound.}
During exploitation, $A_t\ne k_t^\star$ can occur only if $G_t$ fails.
Therefore, for $t\ge2$,
\begin{equation}\label{eq:tie-disagreement-bound}
\mathbb P(A_t\ne k_t^\star,\,E_t)
\le\mathbb P(G_t^c)\le2K S_{\max}^2\,t^{-2}.
\end{equation}
Since a positive-gap selection differs from $k_t^\star$ and the first
round is exploratory, summing Eq.~\eqref{eq:tie-disagreement-bound}
over time gives
\begin{align}
\mathbb E[N_{T,I}^{(k)}]
&\le\mathbb E\!\left[\sum_{t=1}^T
 \mathbf1\{A_t=k,\,A_t\ne k_t^\star,\,E_t\}\right]\notag\\
&\le\frac{\pi^2K S_{\max}^2}{3}.
\label{eq:suboptimal-exploitation-bound}
\end{align}
For each arm $k$, let $M_T^{(k)}$ count the rounds in which $A_t=k\ne k_t^\star$:
\begin{align*}
M_T^{(k)}&:=\sum_{t=1}^T\mathbf1\{A_t=k,\,A_t\ne k_t^\star\},\\
M_T&=\sum_{k=1}^K M_T^{(k)}.
\end{align*}
Every positive-gap selection is a departure, and every exploratory
departure is an exploration round. Thus
\begin{align*}
N_T^{(k)}\le M_T^{(k)}
&\le N_{T,O}^{(k)}\\
&\quad+\sum_{t=1}^T\mathbf1\{A_t=k,\,A_t\ne k_t^\star,\,E_t\}.
\end{align*}

\noindent
\textbf{Step 5: Combining the bounds.} Taking expectations and applying
Eqs.~\eqref{eq:suboptimal-exploration-bound}
and~\eqref{eq:suboptimal-exploitation-bound} gives
\begin{align}
\mathbb E[N_T^{(k)}]
&\le\mathbb E[M_T^{(k)}]\notag\\
&\le(S^{(k)}+1)(\lfloor c\log T\rfloor+1)\notag\\
&\qquad\times(T_{\max}+1)+\frac{\pi^2K S_{\max}^2}{3}.
\label{eq:total-count-bound-k}
\end{align}
The local regret therefore satisfies
\begin{equation}\label{eq:mlrb-regret-bound}
R_{\mathrm{loc}}(T)
\le\sum_{k=1}^K\bar\Delta^{(k)}\,\mathbb E[M_T^{(k)}].
\end{equation}

Applying Eq.~\eqref{eq:absolute-regret-decomposition} from the proof
of Lemma~\ref{lemma:regret-decomposition} gives
\begin{align}
|R_{\mathrm{MLRB}}(T)|
&\le R_{\mathrm{loc}}(T)+H_m\mathbb E[M_T]\notag\\
&\le\sum_{k=1}^K(\bar\Delta^{(k)}+H_m)\,
 \mathbb E[M_T^{(k)}].
\label{eq:policy-regret-departures}
\end{align}
Substituting Eq.~\eqref{eq:total-count-bound-k} gives
Eq.~\eqref{eq:regret-upper-bound}. Since $c$ and $H_m$ are fixed,
$R_{\mathrm{MLRB}}(T)=\mathcal O(\log T)$.
\end{proof}

\endgroup